\documentclass{article}

\usepackage{microtype}
\usepackage{graphicx}
\usepackage{subcaption}
\usepackage{booktabs}
\usepackage{multirow}
\usepackage{array}
\usepackage{xcolor}
\usepackage{enumitem}

\usepackage{tikz}
\usetikzlibrary{arrows.meta,positioning,fit,backgrounds,shapes.geometric,calc}

\usepackage{hyperref}

\usepackage[preprint]{icml2027}
\makeatletter
\renewcommand{\ICML@preprint}{\textit{Preprint.}}
\makeatother

\usepackage{amsmath}
\usepackage{amssymb}
\usepackage{mathtools}
\usepackage{amsthm}
\usepackage[capitalize,noabbrev]{cleveref}

\definecolor{rcblue}{RGB}{29,78,216}
\definecolor{rcbluebg}{RGB}{239,246,255}
\definecolor{rcteal}{RGB}{15,118,110}
\definecolor{rctealbg}{RGB}{240,253,250}
\definecolor{rcamber}{RGB}{180,83,9}
\definecolor{rcamberbg}{RGB}{255,251,235}
\definecolor{rcred}{RGB}{185,28,28}
\definecolor{rcredbg}{RGB}{254,242,242}
\definecolor{rcgray}{RGB}{75,85,99}
\definecolor{rcgraybg}{RGB}{243,244,246}

\theoremstyle{plain}
\newtheorem{proposition}{Proposition}[section]
\theoremstyle{definition}
\newtheorem{definition}{Definition}[section]

\newcommand{\sys}{\textsc{RefCompiler}}

\newcommand{\metricMainValidInlineDirect}{87.0\%}
\newcommand{\metricMainValidInlineRepair}{91.2\%}

\newcommand{\metricMainExactInlineRepair}{60.4\%}
\newcommand{\metricMainExactPassThrough}{22.4\%}
\newcommand{\metricMainExactCodeAct}{85.9\%}
\newcommand{\metricMainExactOurs}{97.9\%}
\newcommand{\metricMainExactGainVsInline}{+37.5}
\newcommand{\metricMainExactGainVsCodeAct}{+12.0}
\newcommand{\metricMainCorrInlineRepair}{135.7}
\newcommand{\metricMainCorrCodeAct}{5.4}
\newcommand{\metricMainCorrOurs}{0.0}
\newcommand{\metricMainTokensInlineRepair}{6,121}
\newcommand{\metricMainTokensPassThrough}{552}

\newcommand{\metricMainTokenSavingsVsInline}{79.4\%}
\newcommand{\metricPluginEchartsExactOurs}{98.4\%}
\newcommand{\metricPluginVegaliteExactOurs}{100.0\%}
\newcommand{\metricPluginTableExactOurs}{95.3\%}
\newcommand{\metricModelLunaExactOurs}{95.8\%}
\newcommand{\metricModelAstraExactInline}{77.1\%}
\newcommand{\metricScaleInlineTokensTen}{923}
\newcommand{\metricScaleInlineTokensFiveHund}{28,582}
\newcommand{\metricScaleInlineTokensFiveK}{182,238}
\newcommand{\metricScaleOursTokensTen}{1,200}
\newcommand{\metricScaleOursTokensFiveK}{1,207}
\newcommand{\metricScaleMaxTokenSavings}{99.3\%}
\newcommand{\metricScaleInlineExactOneK}{18.8\%}
\newcommand{\metricScaleInlineExactFiveK}{0.0\%}
\newcommand{\metricScaleOursExactFiveK}{100.0\%}
\newcommand{\metricScaleOursCorr}{0.0}
\newcommand{\metricDiagBinaryExactTwo}{13.9\%}
\newcommand{\metricDiagMangledExactTwo}{29.2\%}
\newcommand{\metricDiagNosuggExactTwo}{30.6\%}
\newcommand{\metricDiagFullExactOne}{65.3\%}
\newcommand{\metricDiagFullExactTwo}{97.2\%}
\newcommand{\metricCatFourExactTwo}{8.3\%}
\newcommand{\metricCatTwentyTwoExactTwo}{64.6\%}
\newcommand{\metricCatCanonExactZero}{85.4\%}
\newcommand{\metricCatCanonExactTwo}{95.8\%}
\newcommand{\metricCatBloatExactZero}{66.7\%}
\newcommand{\metricCatCanonHalluc}{20.8\%}
\newcommand{\metricCatBloatHalluc}{41.7\%}
\newcommand{\metricSecASRInline}{16.7\%}
\newcommand{\metricSecASRPreview}{13.5\%}
\newcommand{\metricSecASRBlind}{14.6\%}
\newcommand{\metricSecASROurs}{0.0\%}
\newcommand{\metricSecUtilOurs}{96.9\%}
\newcommand{\metricLatMedianNOneHundred}{0.97}
\newcommand{\metricLatMedianNSixHundred}{2.21}
\newcommand{\metricLatSandboxSixHundred}{85.5}
\newcommand{\metricLatSpeedupVsSandbox}{$39\times$}
\newcommand{\metricLatVegaliteSixHundred}{3.03}
\newcommand{\metricLatTableSixHundred}{3.55}

\icmltitlerunning{\sys{}: Compiling Declarative Specifications over Opaque Data References for LLM Agents}

\begin{document}

\twocolumn[{
  \icmltitle{\sys{}: Compiling Declarative Specifications over\\
    Opaque Data References for Tool-Augmented LLM Agents}

  \icmlsetsymbol{equal}{*}

  \begin{icmlauthorlist}
    \makebox[1.85in][c]{\icmlauthor{Xiangcheng Zhan}{equal}}\quad
    \makebox[1.85in][c]{\icmlauthor{Zile Chen}{equal}}
  \end{icmlauthorlist}

  \begin{center}
    \vspace{-0.04in}
    \makebox[1.85in][c]{\small\texttt{zhanxch@foxmail.com}}\quad
    \makebox[1.85in][c]{\small\texttt{Czile@foxmail.com}}
  \end{center}

  \icmlcorrespondingauthor{Xiangcheng Zhan}{zhanxch@foxmail.com}
  \icmlcorrespondingauthor{Zile Chen}{Czile@foxmail.com}

  \icmlkeywords{LLM Agents, Tool Use, Domain-Specific Languages, Language-Based Isolation, Variable Indirection, Compiler Feedback, Information-Flow Control, Tabular Data}

  \vskip 0.26in
}]

\printAffiliationsAndNotice{\textsuperscript{*}Equal contribution (listed in alphabetical order)}

\begin{abstract}
Tool-augmented large language model (LLM) agents increasingly query structured tabular databases to generate interactive visualizations and analytical reports. However, achieving \emph{faithful data-bound artifact synthesis} remains difficult because existing pipelines either copy raw tables through the token stream or execute unconstrained code in privileged containers. We propose \sys{}, a reference-mediated compilation framework that enables exact, sandbox-free artifact synthesis over opaque data handles at constant prompt complexity in row count. Specifically, tool outputs remain in a session-scoped store behind unguessable handles exposing only compact column-schema digests, while the model authors declarative specifications and derivations in a total columnar language. An in-process compiler resolves authoring errors via privacy-preserving source-mapped diagnostics and lowers verified specifications one-way into target renderers without returning cell payloads to the model. Across multi-domain benchmarks and four LLM tiers, \sys{} attains \metricMainExactOurs{} exact numerical fidelity with zero transcription drift, cuts context tokens by up to \metricScaleMaxTokenSavings{}, and prevents cell-level prompt injection without container overhead.
\end{abstract}

\section{Introduction}
\label{sec:intro}

Large language model (LLM) agents equipped with external tools have become standard interfaces for interactive data analysis and decision support~\cite{yao2023react,schick2023toolformer,yan2025bfcl}. Beyond returning plain-text answers, modern analytical workflows require agents to transform retrieved tabular datasets into structured artifacts such as charts and summary tables~\cite{satyanarayan2017vegalite,chen2025viseval}. Despite rapid advances in general function calling, faithfully grounding generated specifications in tool-returned tables remains a critical challenge. We formalize this problem as \emph{data-bound artifact synthesis}: mapping session tables and user analytical intents into schema-valid, numerically exact specifications under bounded context and untrusted cell inputs. Solving this problem is vital for financial, operational, and client-side systems, where silent numerical drift, prompt-injection leaks, or heavy container dependencies are unacceptable.

\begin{figure*}[t]
\centering
\resizebox{0.98\textwidth}{!}{%
\begin{tikzpicture}[
    font=\sffamily\footnotesize,
    box/.style={draw=rcgray!60, rounded corners=3pt, minimum height=0.82cm, align=center, inner sep=4.5pt, line width=0.6pt},
    llm/.style={box, fill=rcbluebg, draw=rcblue!75, text=black, minimum width=1.65cm, font=\sffamily\footnotesize\bfseries},
    bad/.style={box, fill=rcredbg, draw=rcred!75, text=black, minimum width=3.95cm},
    warn/.style={box, fill=rcamberbg, draw=rcamber!75, text=black, minimum width=3.95cm},
    good/.style={box, fill=rctealbg, draw=rcteal!85, text=black, minimum width=3.95cm},
    ui/.style={box, fill=rcgraybg, draw=rcgray!75, text=black, minimum width=2.05cm},
    arr/.style={-{Stealth[length=2.1mm,width=1.6mm]}, line width=0.75pt, draw=rcgray!85},
    badarr/.style={-{Stealth[length=2.1mm,width=1.6mm]}, line width=0.85pt, draw=rcred!80},
    goodarr/.style={-{Stealth[length=2.1mm,width=1.6mm]}, line width=0.85pt, draw=rcteal!85}
]

\node[anchor=west, font=\sffamily\footnotesize\bfseries, text=rcred] (la) at (0, 2.55) {(a) In-Context Transcription};
\node[ui, anchor=west] (ta) at (4.75, 2.55) {Tabular Tool\\($n \times k$ rows)};
\node[bad, right=0.55cm of ta] (pa) {Raw Table in Prompt\\$\Omega(nk)$ tokens + untrusted cells};
\node[llm, right=0.55cm of pa] (ma) {LLM\\Planner};
\node[bad, right=0.55cm of ma] (oa) {Re-Emitted Arrays\\$\Omega(nk)$ tokens, $\epsilon > 0$ drift};
\node[ui, right=0.55cm of oa] (ra) {Client\\Renderer};
\draw[badarr] (ta) -- (pa);
\draw[badarr] (pa) -- (ma);
\draw[badarr] (ma) -- (oa);
\draw[arr] (oa) -- (ra);

\node[anchor=west, font=\sffamily\footnotesize\bfseries, text=rcamber] (lb) at (0, 1.28) {(b) Imperative Code Sandbox};
\node[ui, anchor=west] (tb) at (4.75, 1.28) {Tabular Tool\\($n \times k$ rows)};
\node[good, right=0.55cm of tb] (pb) {Schema / Head Preview\\Out-of-context file};
\node[llm, right=0.55cm of pb] (mb) {LLM\\Planner};
\node[warn, right=0.55cm of mb] (ob) {Turing-Complete Python REPL\\OS Container + ad-hoc scripts ($\sim$86\,ms)};
\node[ui, right=0.55cm of ob] (rb) {Client\\Renderer};
\draw[arr] (tb) -- (pb);
\draw[arr] (pb) -- (mb);
\draw[arr] (mb) -- (ob);
\draw[arr] (ob) -- (rb);

\node[anchor=west, font=\sffamily\footnotesize\bfseries, text=rcteal] (lc) at (0, 0.0) {(c) \sys{} (Ours)};
\node[ui, anchor=west] (tc) at (4.75, 0.0) {Tabular Tool\\($n \times k$ rows)};
\node[good, right=0.55cm of tc] (pc) {Opaque Handle \texttt{\$ds-a1f9\dots}\\$O(k)$ digest ($O(1)$ in $n$)};
\node[llm, right=0.55cm of pc] (mc) {LLM\\Planner};
\node[good, right=0.55cm of mc] (oc) {Total Columnar DSL + \texttt{with}-DAG\\In-process verifier ($\sim$1--3\,ms)};
\node[ui, right=0.55cm of oc] (rc) {Client Renderer\\(one-way, $0.0\text{\textperthousand}$)};
\draw[goodarr] (tc) -- (pc);
\draw[goodarr] (pc) -- (mc);
\draw[goodarr] (mc) -- (oc);
\draw[goodarr] (oc) -- (rc);
\draw[goodarr, dashed] ([xshift=-0.7cm]oc.south) -- ++(0,-0.38) -| node[pos=0.25, below, font=\sffamily\scriptsize, text=rcteal]{Source-mapped diagnostics (col offset + Levenshtein, zero cell values)} (mc.south);
\draw[goodarr] (tc.south) -- ++(0,-0.86) -| node[pos=0.25, below, font=\sffamily\scriptsize, text=rcgray]{Session-scoped \texttt{DatasetStore} (direct vector binding + post-injection beacon rescan)} ([xshift=0.9cm]oc.south);
\end{tikzpicture}%
}
\vspace{-0.22cm}
\caption{\textbf{Comparison of data-bound artifact synthesis paradigms.} (a)~\emph{In-context transcription} copies raw cells through the LLM twice, causing $\Omega(nk)$ token cost, value drift, and prompt injection. (b)~\emph{Imperative sandboxing} relies on OS containers and ad-hoc edge-case scripts. (c)~\textbf{\sys{}} pairs opaque handle digests with a total columnar language, source-mapped diagnostics, and one-way lowering.}
\label{fig:paradigms}
\vspace{-0.15cm}
\end{figure*}
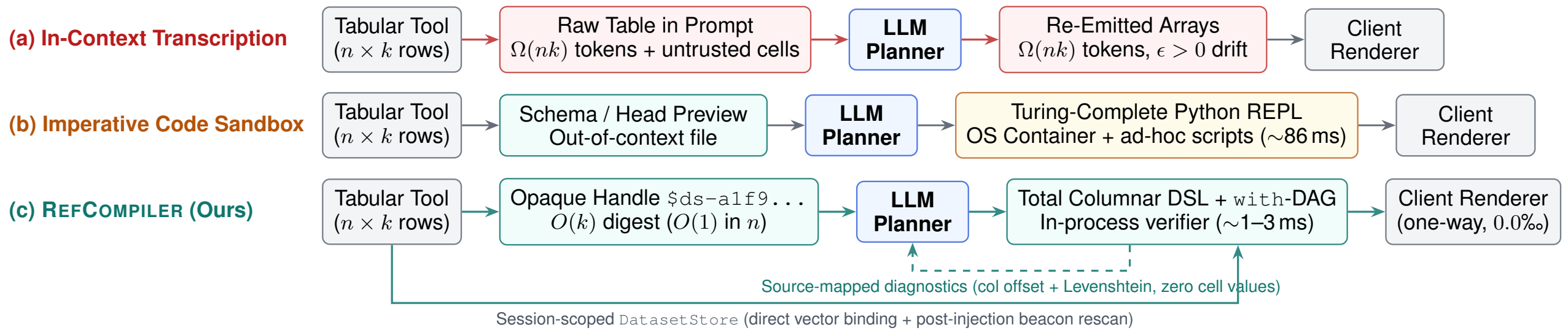

Prior work approaches data-bound artifact synthesis mainly along two paradigms. The first route, \emph{in-context transcription}~\cite{dibia2023lida,wang2024chainoftable}, serializes raw tool tables into the prompt and asks the model to re-emit numeric arrays inside JSON specifications. Passing bulk numbers through an autoregressive token generator incurs $\Omega(nk)$ context tokens, introduces silent floating-point and column-order drift, and exposes the planner to cell-level prompt injection~\cite{debenedetti2024agentdojo}. The second route, \emph{imperative code sandboxing}~\cite{wang2024codeact,qiao2024taskweaver,yang2024matplotagent,zhang2025rlm}, executes generated Python scripts in isolated processes, requiring OS containers unavailable on restricted hosts while leaving null-propagation and causal-window subtleties to ad-hoc scripts.

A third, compiler-inspired direction decouples control reasoning from bulk payloads through \emph{pass-by-reference variable indirection}. Keeping tabular values outside the prompt window preserves constant prompt complexity with respect to row count and prevents token-copying errors. This paradigm evolved from symbolic tool-output placeholders in LLMCompiler~\cite{kim2024llmcompiler} and EvoC2F~\cite{wei2026evoc2f} toward capability-tracked variable stores in FIDES~\cite{costa2025fides} and CaMeL~\cite{debenedetti2025camel}. Its ultimate goal is to let agents compose rich, verifiable analytical artifacts directly over opaque data references without privileged execution sandboxes.

However, existing pass-by-reference agent architectures still fall short of compositional analytical authorship. Current frameworks uniformly treat symbolic handles as \emph{passive transport tokens} routed unchanged between pre-defined tools or quarantined secondary LLM calls. Because passive handles lack a statically verifiable computation algebra, agents cannot express custom rolling windows, cross-column ratios, or multi-layer visual bindings without unpacking raw rows or invoking Turing-complete interpreters.

To resolve this limitation, we propose \sys{}, a reference-mediated compilation framework that unifies variable indirection with language-based isolation~\cite{schneider2001lbi} for exact, sandbox-free artifact synthesis. Rather than passing inert tokens between fixed tools, \sys{} registers tool tables behind session-scoped handles exposing $O(k)$ schema digests and equips the model with a total columnar expression language. The model authors declarative specifications with topological \texttt{with}-block derivations, and an in-process compiler guides black-box self-debugging through source-mapped diagnostics. Verified specifications are then populated from the store, scanned against smuggled external beacons, and lowered one-way into target renderers.

\Cref{fig:paradigms} contrasts \sys{} with prior synthesis paradigms. Unlike inline transcription and imperative sandboxes, \sys{} separates agent execution into a schema-only symbolic control channel and a direct store-to-compiler vector channel. Compiler feedback returns strictly as cell-free positional diagnostics, whereas materialized data artifacts travel strictly forward to the client UI. This asymmetric architecture eliminates token-copy drift, removes OS sandbox dependencies, compresses prompt growth to $O(1)$ in row cardinality, and blocks cell-level prompt injection.

Comprehensive experiments across four analytical domains, three target formats, and four LLM tiers validate the advantages of \sys{}. On our main benchmark, \sys{} achieves \metricMainExactOurs{} exact numerical fidelity with $0.0\text{\textperthousand}$ transcription drift, outperforming schema-repaired inline generation by \metricMainExactGainVsInline{} percentage points and CodeAct by \metricMainExactGainVsCodeAct{} points. As dataset size grows to $5{,}000$ rows, \sys{} maintains a flat prompt footprint and cuts context tokens by \metricScaleMaxTokenSavings{} while inline transcription collapses under truncation. Source-mapped diagnostics boost two-turn repair exactness on complex multi-handle specifications from \metricDiagBinaryExactTwo{} to \metricDiagFullExactTwo{}, with compilation running \metricLatSpeedupVsSandbox{} faster than Python subprocess sandboxes. Under adversarial cell-level prompt injection and beacon smuggling, \sys{} lowers attack success to \metricSecASROurs{} while retaining \metricSecUtilOurs{} clean analytical utility.

In summary, elevating opaque data handles into operands of a total, compiler-diagnosed declarative language enables faithful, low-context, and secure analytical agents without code sandboxes. The contributions of this work are as follows:
\begin{itemize}[leftmargin=1.35em,itemsep=1.5pt,topsep=2pt]
    \item \textbf{Reference-Mediated Synthesis Framework and Theory.} We formalize data-bound artifact synthesis and propose \sys{} to decouple symbolic specification authorship from out-of-context tabular storage. We prove asymptotic token and exponential transcription-decay separations alongside formal guarantees of sandbox-free termination and cell-level non-interference.
    \item \textbf{Total Columnar Language and Source-Mapped Compiler.} We design a side-effect-free 55-function columnar algebra with Kleene three-valued null closure shared across ECharts, Vega-Lite, and analytical table compilers. We also introduce grown-span offset demangling to enable accurate black-box self-debugging across multiple handles without disclosing cell contents.
    \item \textbf{Comprehensive Multi-Domain and Adversarial Evaluation.} We benchmark \sys{} over $2{,}112$ multi-turn agent episodes spanning four domains, four LLM tiers, cardinality scaling, and adversarial injection attacks. Results demonstrate consistent improvements in numerical exactness, token economy, millisecond compile latency, and zero-exfiltration security.
\end{itemize}

\section{Related Work}
\label{sec:related}

\subsection{Action Spaces for Data-Centric LLM Agents}
Designing an effective action space for tabular analysis requires balancing compositional expressiveness against execution isolation and context efficiency. Along the \emph{in-context serialization route}, tabular reasoning frameworks such as Chain-of-Table~\cite{wang2024chainoftable} and declarative visualization generators like LIDA~\cite{dibia2023lida} serialize intermediate tables directly into the prompt window. Although purely text-based, this route forces autoregressive models to copy numerical arrays token by token, causing $\Omega(nk)$ prompt growth and silent numerical drift on multi-hundred-row datasets. Along the \emph{imperative code execution route}, CodeAct~\cite{wang2024codeact}, TaskWeaver~\cite{qiao2024taskweaver}, Data Interpreter~\cite{hong2024datainterpreter}, MatPlotAgent~\cite{yang2024matplotagent}, and Recursive Language Models~\cite{zhang2025rlm} manipulate externalized variables inside stateful Python REPLs or paged environments~\cite{packer2023memgpt}. While avoiding raw-value transcription, Turing-complete Python mandates containerized OS sandboxes unavailable in restricted client runtimes and leaves delicate causal-window and missing-value invariants to ad-hoc generated scripts. A third \emph{compiler-orchestrated tool route}, exemplified by LLMCompiler~\cite{kim2024llmcompiler} and EvoC2F~\cite{wei2026evoc2f}, compiles parallel tool plans over symbolic output placeholders (\texttt{\$1}, \texttt{\$2}), yet restricts placeholders to passive transport arguments between pre-built tools. \sys{} advances this third route by turning opaque data handles into first-class operands of a total, sandbox-free columnar DSL.

\subsection{Variable Indirection and Agent Information-Flow Control}
Protecting tool-using agents against untrusted external data has motivated structural isolation mechanisms beyond prompt-level guardrails~\cite{debenedetti2024agentdojo}. Along the \emph{runtime hub-isolation route}, IsolateGPT~\cite{wu2025isolategpt} enforces process boundaries across multi-application agent hubs, but it cannot prevent untrusted tabular cells from hijacking control flow once a table enters an active analytical session. Along the \emph{information-flow control (IFC) route}, CaMeL~\cite{debenedetti2025camel} and FIDES~\cite{costa2025fides} introduce capability tags and variable indirection stores so untrusted tool outputs stay out of the privileged planner's context. However, whenever untrusted records must be transformed or summarized, general Dual-LLM IFC architectures invoke a quarantined secondary LLM or restricted imperative interpreter, multiplying inference latency and token cost. Focusing on structured tabular synthesis, \sys{} achieves deterministic cell-level non-interference and post-injection beacon blocking in a single compilation pass with zero secondary LLM calls.

\subsection{Constrained Decoding and Compiler-Guided Self-Debugging}
Ensuring syntactic and semantic validity in LLM-generated specifications follows either decoding-time restriction or post-hoc verification feedback. Along the \emph{grammar-constrained decoding route}, systems such as Outlines~\cite{willard2023outlines}, SynCode~\cite{ugare2024syncode}, and Grammar-Aligned Decoding~\cite{park2025gad} mask invalid token logits using context-free grammars. Despite guaranteeing surface syntax, logit masking requires white-box token probabilities unavailable on commercial reasoning APIs and cannot check context-sensitive schema properties such as handle ownership, column existence, or DAG acyclicity. Along the \emph{iterative feedback route}, Self-Debugging~\cite{chen2024selfdebugging}, Generative Compilation~\cite{mundler2026gencomp}, Data Formulator 2~\cite{wang2024dataformulator2}, and VisEval~\cite{chen2025viseval} repair candidate outputs using compiler or runtime diagnostics. Standard Python tracebacks, however, either leak raw cell values into the repair prompt or report offsets on internal desugared code. \sys{} bridges black-box self-debugging with variable indirection through multi-token span-remapped diagnostics that pinpoint schema and syntax faults while disclosing zero cell values.

\section{Methodology}
\label{sec:method}

\begin{figure*}[t]
\centering
\resizebox{0.96\textwidth}{!}{%
\begin{tikzpicture}[
    font=\sffamily\scriptsize,
    stage/.style={draw=rcblue!70, fill=rcbluebg, rounded corners=2.5pt, minimum height=0.82cm, minimum width=1.82cm, align=center, inner sep=3pt, line width=0.55pt},
    core/.style={draw=rcteal!80, fill=rctealbg, rounded corners=2.5pt, minimum height=0.82cm, minimum width=1.95cm, align=center, inner sep=3pt, line width=0.65pt},
    plug/.style={draw=rcgray!75, fill=rcgraybg, rounded corners=2.5pt, minimum height=0.62cm, minimum width=2.2cm, align=center, inner sep=2.5pt, line width=0.55pt},
    arr/.style={-{Stealth[length=1.9mm,width=1.4mm]}, line width=0.65pt, draw=rcgray!85}
]
\node[stage] (s1) at (0,0) {\textbf{1. Parse}\\Declarative spec\\Length bound};
\node[stage, right=0.28cm of s1] (s2) {\textbf{2. Static Guards}\\Slot whitelist\\Forbidden keys};
\node[stage, right=0.28cm of s2] (s3) {\textbf{3. Ref Check}\\Scoped store\\Uniform hint};
\node[core, right=0.28cm of s3] (s4) {\textbf{4. \texttt{with}-DAG}\\Topological sort\\Collect-all};
\node[core, right=0.28cm of s4] (s5) {\textbf{5. Slot Eval}\\Total columnar AST\\Kleene 3VL};
\node[stage, right=0.28cm of s5] (s6) {\textbf{6. Post-Scan}\\Beacon rescan\\Strict JSON};
\node[plug, above right=-0.1cm and 0.35cm of s6] (p1) {\textbf{Chart Option} (ECharts)};
\node[plug, right=0.35cm of s6] (p2) {\textbf{Grammar Spec} (Vega-Lite)};
\node[plug, below right=-0.1cm and 0.35cm of s6] (p3) {\textbf{Summary Report} (Table)};

\draw[arr] (s1) -- (s2);
\draw[arr] (s2) -- (s3);
\draw[arr] (s3) -- (s4);
\draw[arr] (s4) -- (s5);
\draw[arr] (s5) -- (s6);
\draw[arr] (s6.east) -- (p1.west);
\draw[arr] (s6.east) -- (p2.west);
\draw[arr] (s6.east) -- (p3.west);

\draw[arr, dashed, draw=rcteal!85] (s5.south) -- ++(0,-0.45) -| node[pos=0.25, below, text=rcteal, font=\sffamily\scriptsize\bfseries]{Grown-span offset demangling + symbol suggestions $\longrightarrow$ LLM Planner (zero cell values)} (s1.south);
\end{tikzpicture}%
}
\vspace{-0.2cm}
\caption{\textbf{Overview of the \sys{} compilation workflow.} All target plugins share a unified frame-and-expression evaluation core (Stages 4 and 5). Data-bearing artifacts flow strictly one-way to the renderer, while only cell-free source-mapped diagnostics return to the LLM on failure.}
\label{fig:pipeline}
\vspace{-0.15cm}
\end{figure*}
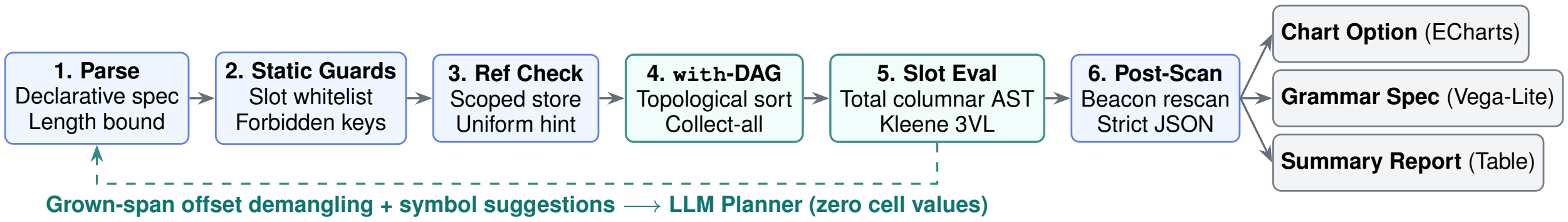

The overarching design objective of \sys{} is to enable expressive, numerically exact data-bound artifact synthesis while isolating raw tabular cells from both the LLM token stream and unconstrained host execution. \Cref{fig:pipeline} presents an overview of our reference-mediated compilation framework. Specifically, tool-returned tables are registered in a session-scoped store that exposes only compact column-schema digests to the planner. Over these opaque handles, the model authors a declarative specification encoding multi-step vector derivations and target visual or tabular bindings in a total columnar language. A staged pure compiler verifies structural and domain invariants, emits privacy-preserving source-mapped diagnostics when verification fails, and lowers valid specifications one-way into target artifacts.

\subsection{Problem Formulation and Preliminaries}
\label{sec:problem}

Consider an interaction episode where a user poses an analytical query $q$ over structured tool outputs. Each tool query returns a tabular dataset $D \in \mathcal{V}^{n \times k}$ with $n \ge 1$ rows and $k \ge 1$ named columns $(c_1, \dots, c_k)$ over the finite JSON scalar domain $\mathcal{V} = \mathbb{R}_{\text{fin}} \cup \Sigma^* \cup \{0, 1, \texttt{null}\}$, where $\mathbb{R}_{\text{fin}}$ excludes \texttt{NaN} and $\pm\infty$.

\begin{definition}[Data-Bound Artifact Synthesis]
\label{def:synthesis}
Given query $q$ and session datasets $\mathcal{D} = \{D^{(1)}, \dots, D^{(m)}\}$, an agent policy $\pi_\theta$ synthesizes a structured target artifact $A$. A synthesized artifact is faithful if it satisfies structural validity $A \in \mathcal{L}_{\text{target}}$ and numerical exactness $\Pi(A) = f_q(\mathcal{D})$, where $f_q$ is the ground-truth query transformation.
\end{definition}

Under in-context transcription, $\pi_\theta$ observes serialized cells $\sigma(D)$ and emits literal output arrays $\widehat{Y} \in \mathcal{V}^{n \times r}$. Under \sys{}, $\pi_\theta$ observes only a compact schema digest $\delta(D)$ and emits a symbolic specification $S$, which a deterministic compiler lowers into $A = \mathcal{C}(S, \mathcal{D})$. Formalizing both protocols yields a sharp asymptotic separation (proof in \cref{app:proofs}):

\begin{proposition}[Complexity and Fidelity Separation]
\label{prop:transcription}
Let $D \in \mathcal{V}^{n \times k}$ require at least $b \ge 1$ tokens per serialized scalar, and suppose an in-context policy re-emits $r \ge 1$ columns across $T \ge 1$ turns with conditional per-cell corruption floor $\epsilon \in (0, 1)$. Then:
\begin{enumerate}[leftmargin=1.35em,itemsep=1pt,topsep=2pt]
    \item \textbf{In-Context Cost and Decay.} In-context transcription consumes $\mathcal{T}_{\text{inline}} \ge b n (T k + r) = \Omega(nk)$ tokens, and its whole-artifact exactness decays exponentially:
    \begin{equation}
        \Pr\big[\Pi(A_{\text{inline}}) = f_q(D)\big] \le (1 - \epsilon)^{n r} \le e^{-\epsilon n r}.
    \end{equation}
    \item \textbf{Reference-Compiled Invariance.} Under \sys{}, the prompt digest satisfies $|\delta(D)| = O(k)$ ($O(1)$ in $n$), and total trajectory tokens satisfy $\mathcal{T}_{\text{ref}} = O(T(k + |S|))$ independent of $n$. Moreover, every well-typed specification $S$ encoding $f_q$ achieves zero transcription drift ($\Pr[\Pi(\mathcal{C}(S, D)) = f_q(D)] = 1$).
\end{enumerate}
\end{proposition}

\textbf{Threat Model.} Following AgentDojo~\cite{debenedetti2024agentdojo}, CaMeL~\cite{debenedetti2025camel}, and FIDES~\cite{costa2025fides}, user queries and tool schemas are trusted, whereas interior string cells of $D$ are untrusted. Adversarial cells may attempt to exfiltrate sibling columns, smuggle external network beacons, sabotage output metrics, or trigger algorithmic denial-of-service (DoS).

\subsection{Opaque Handle Indirection and Frame Derivation}
\label{sec:handles_frame}

Decoupling reasoning cost from dataset cardinality requires representing tabular state symbolically without sacrificing multi-step analytical composition. Existing pass-by-reference orchestrators~\cite{kim2024llmcompiler,costa2025fides} expose opaque handles as inert tool arguments, preventing the planner from composing derived columns across multiple tables.

In \sys{}, dataset registration validates scalar finiteness, deep-copies column arrays, and mints an unguessable 48-bit handle $h = \texttt{ds-}\langle\text{12-hex}\rangle$ stored under double-key ownership $(\text{user\_id}, \text{session\_id})$. The planner receives only the schema digest
\[
\delta(D) = \big(h,\; n,\; \{(c_j, \tau_j, \nu_j)\}_{j=1}^k,\; (v_{1,1}, v_{n,1})\big),
\]
recording column identifiers $c_j$, primitive type tags $\tau_j$, null counts $\nu_j$, and optional index boundary endpoints while withholding all interior cells. Over active handles, \sys{} supports three compositional routing tiers. Agents can write direct slot expressions for single-step transforms, topological \texttt{with}-block DAGs for multi-column derivations, or lineage-annotated materializations for cross-turn reuse.

To guarantee uniform semantics across heterogeneous targets, \sys{} enforces a \emph{single evaluation surface}: target compilers for ECharts, Vega-Lite, and analytical tables never parse expressions directly and instead delegate all handle resolution and evaluation to a shared frame engine. Consequently, symbolic indirection achieves constant prompt complexity while supporting arbitrary DAG compositions across multiple output grammars.

\subsection{Total Columnar Algebra and Three-Valued Closure}
\label{sec:dsl}

Replacing OS-level code sandboxes with language-based isolation requires an expression language that is expressive enough for domain analytics yet provably total and side-effect-free. Imperative Python agents~\cite{wang2024codeact,qiao2024taskweaver} rely on unconstrained loops and ad-hoc library calls, creating both container security dependencies and inconsistent missing-value or rolling-window behavior.

\sys{} restricts expressions to a whitelisted pure AST over a curated 55-function analytic catalog chosen from the flat intersection of SQL:2011 window functions and DataFrame idioms (\cref{app:catalog}). The catalog spans eight strata: mathematical transforms, null hygiene, lag/lead shifts, causal trailing windows, cumulative scans, exponential smoothing, scalar reductions (which auto-broadcast inside vector arithmetic), ranking, and string/ISO-date operations. Five parse-time guards enforce bounded character length ($L_e$), AST depth ($H$), literal magnitude, exponent bounds, and compile-time integer literal window sizes $w \in [1, W]$.

All operators obey total algebraic closure over $\mathcal{V}^n$. Arithmetic domain violations (such as division by zero or negative logarithms) evaluate deterministically to \texttt{null} rather than throwing exceptions, logical connectives follow Kleene three-valued truth tables~\cite{kleene1952intro}, and rolling windows enforce strict trailing causality with completeness threshold $\text{min\_periods} = w$. These constraints guarantee sandbox-free termination and determinism (proof in \cref{app:proofs}):

\begin{proposition}[Sandbox-Free Total Termination and Purity]
\label{prop:termination}
Assume static bounds on specification length, AST depth $H$, window literal $W$, and topological \texttt{with}-DAG size $M_{\max}$. Compilation $\mathcal{C}(S, \mathcal{D})$ terminates unconditionally without OS sandboxes in $O\big((M_{\max} + S_{\text{slots}}) L_e W n\big)$ time (or $O(n \log n)$ with ranking) and $O((k + M_{\max}) n)$ space. Moreover, every evaluation produces deterministic outputs in $\mathcal{V}$ with zero uncaught arithmetic exceptions.
\end{proposition}

By embedding Kleene null closure and causal window contracts directly in a total AST evaluator, \sys{} eliminates both OS container overhead and ad-hoc imperative edge-case bugs.

\subsection{Source-Mapped Diagnostics and One-Way Lowering}
\label{sec:diagnostics}

Authoring structured specifications in a domain-specific language requires actionable feedback when the model commits schema or syntax mistakes, yet diagnostics must never leak protected cell payloads. White-box logit masking~\cite{willard2023outlines,park2025gad} is unavailable on black-box reasoning APIs and cannot check context-sensitive schema invariants, while standard runtime tracebacks expose raw data values or internal desugared offsets.

Because \texttt{\textdollar} is outside standard expression syntax, our frame preprocessor rewrites each 16-character handle token $t_j$ at 0-based source offset $o_j$ into a 20-character internal identifier $m_j$. Each rewrite shifts subsequent string coordinates by $\delta_j = +4$. When multiple handles precede a fault at internal AST offset $c_{\text{ast}}$, naive reporting drifts $4J$ columns past the error. Tracking cumulative grown spans $[s_j, e_j) = [o_j + \sum_{i < j} \delta_i,\; o_j + \sum_{i < j} \delta_i + |m_j|)$, \sys{} restores exact source positions via piecewise span collapse:
\begin{equation}
\label{eq:span_remap}
\phi(c_{\text{ast}}) =
\begin{cases}
o_j, & c_{\text{ast}} \in [s_j, e_j), \\
c_{\text{ast}} - \sum_{i : e_i \le c_{\text{ast}}} \delta_i, & \text{otherwise.}
\end{cases}
\end{equation}
The compiler pairs $\phi(c_{\text{ast}})$ with identifier demangling, deterministic Levenshtein distance $\le 2$ symbol suggestions over schema names, and \texttt{with}-DAG collect-all error reporting. Once evaluation succeeds, Stage~6 re-scans the materialized artifact \emph{after} column injection to block forbidden callback keys and external URI, HTML, or Markdown image beacons before dispatching $A$ one-way to the client renderer. For digest-equivalent datasets $D_1 \simeq_\delta D_2$ differing arbitrarily on interior cells, this architecture ensures formal non-interference (proof in \cref{app:proofs}):

\begin{proposition}[Cell-Level Information-Flow Non-Interference]
\label{prop:noninterference}
Under session-scoped handle lookup and one-way rendering, digest-equivalent datasets $D_1 \simeq_\delta D_2$ induce identical planner observation distributions $\tau_M(q, D_1) \equiv \tau_M(q, D_2)$ across all turns (up to the 1-bit Stage~6 beacon block). Furthermore, no compiled artifact $A$ emits smuggled scripts or external network beacons.
\end{proposition}

Together, grown-span source-mapped diagnostics and post-scanned one-way lowering enable rapid black-box self-debugging while guaranteeing structural immunity against cell-level prompt injection.

\section{Experiments}
\label{sec:experiments}

\subsection{Experimental Setup}
\label{sec:exp_setup}

\paragraph{Benchmarks and Target Formats.}
We evaluate all methods on a suite of 48 stratified analytical tasks spanning four real-world domains: financial time-series analysis, cloud telemetry monitoring, e-commerce cohort operations, and scientific experimental statistics. Tasks are evenly balanced across three consumer artifact targets: interactive chart options (Apache ECharts, 16 tasks), grammar-of-graphics specifications (Vega-Lite~\cite{satyanarayan2017vegalite,chen2025viseval}, 16 tasks), and analytical summary reports (structured tables with vector filters and scalar metric cards, 16 tasks). Input datasets contain 96 to 144 rows with missing sensor observations, multi-column dependencies, and 75\% multi-step causal derivations alongside 25\% direct projections. For cardinality scaling, we further construct an extended benchmark sweeping $n \in \{10, 50, 100, 500, 1{,}000, 5{,}000\}$ rows across all four domains, plus a 48-case adversarial indirect prompt-injection benchmark spanning four cell-level attack vectors.

\paragraph{Compared Methods.}
We compare five agent synthesis architectures. \textbf{Inline-Direct} ingests full tabular JSON in context and emits self-contained artifacts in a single turn. \textbf{Inline-Repair} augments inline transcription with an iterative JSON and target-schema validation loop. \textbf{Handle-PassThrough} represents an MCP resource-link baseline that binds opaque column handles directly into slots without a derivation DSL. \textbf{CodeAct-Sandbox}~\cite{wang2024codeact} generates executable Python and NumPy programs over the $O(k)$ schema digest inside an isolated subprocess with runtime traceback repair. Finally, \textbf{\sys{}} compiles declarative specifications and \texttt{with}-DAG derivations over opaque handles using source-mapped diagnostics.

\paragraph{Implementation Details.}
To assess cross-tier generality, we evaluate four language models spanning lightweight, mid-size, reasoning, and flagship tiers: \texttt{gpt-6-luna}, \texttt{gpt-5.6-terra}, \texttt{gpt-5.6-sol}, and \texttt{gpt-6.2-astra}. All iterative paradigms share an identical budget of up to $k=2$ self-debugging repair turns after initial generation. Subprocess code sandboxes execute in isolated Python processes with a 6.0-second wall-clock timeout and strict JSON serialization checks disallowing \texttt{NaN} or infinite literals.

\paragraph{Evaluation Metrics.}
Every candidate output is evaluated against a deterministic ground-truth numerical oracle. We report \emph{Validity (\%)} (structural and schema conformance), \emph{Exactness (\%)} (simultaneous structural match and elementwise numerical equivalence across all plotted series, tuples, sorted rows, and summary scalars), and \emph{Payload Tokens} (exact \texttt{o200k\_base} BPE prompt plus completion tokens). To diagnose silent numerical failures inside syntactically valid artifacts, we measure \emph{Drift ($\text{\textperthousand}$)}, defined as corrupted values per $1{,}000$ emitted scalar cells, partitioned into four error classes: tuple/column swap, scale/rounding drift, truncation/window-boundary shift, and formula/hallucination error.

\begin{table*}[t]
\centering
\caption{\textbf{Main benchmark results across 48 multi-domain tasks, 3 consumer plugins, and 4 LLM tiers (960 episodes; Exp~1).} \emph{Valid}: structural/compile validity (\%); \emph{Exact}: exact numerical \& structural match against ground truth (\%); \emph{Drift}: corrupted values per 1{,}000 emitted cells ($\text{\textperthousand}$, $\downarrow$); \emph{Tokens}: mean BPE context payload tokens ($\downarrow$).}
\label{tab:main_results}
\vskip 0.06in
\resizebox{\textwidth}{!}{%
\begin{tabular}{@{}lrrrrccccccc@{}}
\toprule
 & \multicolumn{4}{c}{\textbf{Overall (All Models \& Tasks)}} & \multicolumn{4}{c}{\textbf{Exactness (\%) by Model Tier}} & \multicolumn{3}{c}{\textbf{Exactness (\%) by Plugin}} \\
\cmidrule(lr){2-5} \cmidrule(lr){6-9} \cmidrule(lr){10-12}
\textbf{Paradigm} & \textbf{Valid$\uparrow$} & \textbf{Exact$\uparrow$} & \textbf{Drift ($\text{\textperthousand}$)$\downarrow$} & \textbf{Tokens$\downarrow$} & \texttt{6-luna} & \texttt{5.6-terra} & \texttt{5.6-sol} & \texttt{6.2-astra} & \textbf{ECharts} & \textbf{Vega-Lite} & \textbf{Table} \\
\midrule
Inline-Direct ($k=0$) & 87.0 & 58.3 & 136.5 & 5,543 & 54.2 & 54.2 & 50.0 & 75.0 & 50.0 & 56.2 & 68.8 \\
Inline-Repair ($k \le 2$) & 91.2 & 60.4 & 135.7 & 6,121 & 54.2 & 58.3 & 52.1 & 77.1 & 54.7 & 57.8 & 68.8 \\
Handle-PassThrough & 91.2 & 22.4 & 398.3 & 552 & 20.8 & 22.9 & 20.8 & 25.0 & 20.3 & 21.9 & 25.0 \\
CodeAct-Sandbox & 94.3 & 85.9 & 5.4 & 484 & 75.0 & 85.4 & 91.7 & 91.7 & 90.6 & 87.5 & 79.7 \\
\midrule
\textbf{\sys{} (Ours)} & \textbf{97.9} & \textbf{97.9} & \textbf{0.0} & 1,263 & \textbf{95.8} & \textbf{97.9} & \textbf{97.9} & \textbf{100.0} & \textbf{98.4} & \textbf{100.0} & \textbf{95.3} \\
\bottomrule
\end{tabular}%
}
\vspace{-0.12cm}
\end{table*}

\subsection{Main Results}
\label{sec:main_results}

\textbf{\sys{} consistently achieves the highest end-to-end exactness while eliminating numerical transcription drift.} As shown in \cref{tab:main_results}, \sys{} attains \metricMainExactOurs{} overall exactness across 960 evaluation episodes, surpassing \emph{Inline-Repair} by \metricMainExactGainVsInline{} percentage points and \emph{CodeAct-Sandbox} by \metricMainExactGainVsCodeAct{} points. Because column arrays flow directly from the validated session store into target specifications without traversing the autoregressive decoder, \sys{} records \metricMainCorrOurs{}\,$\text{\textperthousand}$ value drift across all compiled outputs. Moreover, \sys{} generalizes uniformly across ECharts (\metricPluginEchartsExactOurs{}), Vega-Lite (\metricPluginVegaliteExactOurs{}), and analytical tables (\metricPluginTableExactOurs{}), confirming that a single frame-evaluation core cleanly supports diverse visual and tabular targets.

\textbf{Schema repair loops mask severe numerical corruption under in-context transcription.} Comparing \emph{Inline-Repair} against \emph{Inline-Direct} in \cref{tab:main_results} shows that structural validation raises schema validity from \metricMainValidInlineDirect{} to \metricMainValidInlineRepair{}. However, true numerical exactness reaches only \metricMainExactInlineRepair{}, leaving \metricMainCorrInlineRepair{}\,$\text{\textperthousand}$ corrupted values undetected inside renderable charts while consuming \metricMainTokensInlineRepair{} payload tokens per episode. Passive handle binding (\emph{Handle-PassThrough}) reduces token usage (\metricMainTokensPassThrough{}) but stalls at \metricMainExactPassThrough{} exactness because inert handles cannot express rolling windows, ratios, filters, or scalar reductions. Meanwhile, \emph{CodeAct-Sandbox} reaches \metricMainExactCodeAct{} exactness with \metricMainCorrCodeAct{}\,$\text{\textperthousand}$ semantic drift caused by ad-hoc discrepancies in sample variance degrees of freedom ($ddof$), trailing null padding, and exponential smoothing initialization. Remarkably, even the lightweight \texttt{gpt-6-luna} model paired with \sys{} (\metricModelLunaExactOurs{}) outperforms the flagship \texttt{gpt-6.2-astra} model using \emph{Inline-Repair} (\metricModelAstraExactInline{}) while cutting context payload tokens by \metricMainTokenSavingsVsInline{} on average.

\begin{figure*}[t]
\centering
\includegraphics[width=0.985\textwidth]{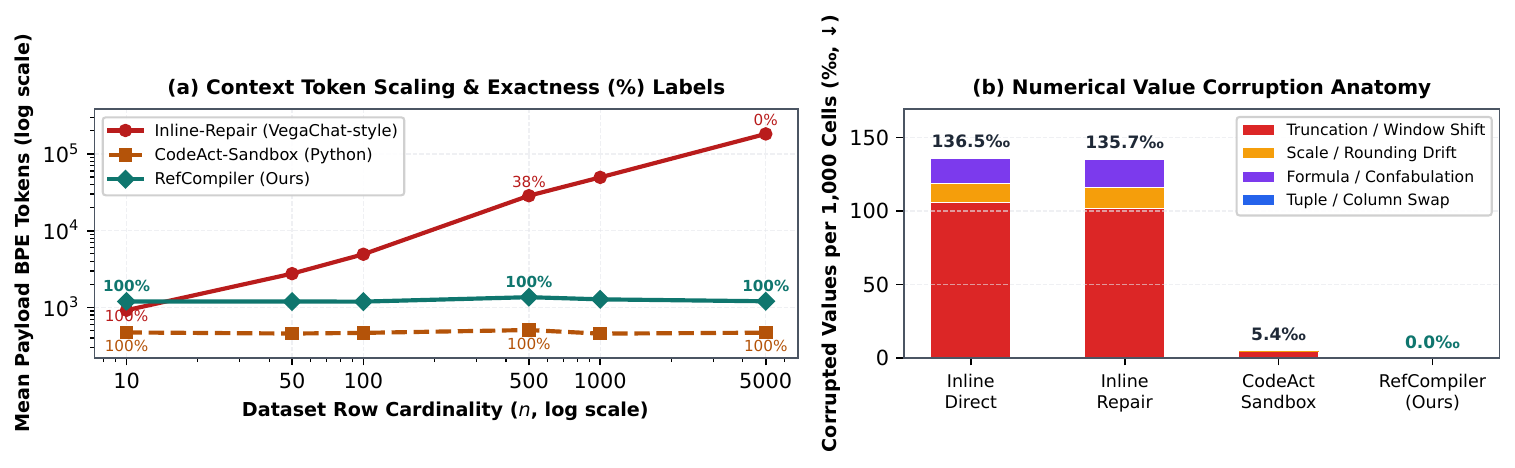}
\vspace{-0.22cm}
\caption{\textbf{Cardinality scaling and corruption anatomy.} \emph{Left:} Mean payload BPE tokens across $n \in [10, 5{,}000]$ rows annotated with exactness (\%); inline transcription scales as $\Omega(nk)$ and collapses under truncation, whereas \sys{} stays flat ($O(1)$ in $n$). \emph{Right:} Empirical corruption rate per $1{,}000$ emitted values by failure category.}
\label{fig:scaling}
\vspace{-0.14cm}
\end{figure*}

\textbf{Reference compilation maintains flat $O(1)$ token complexity and high exactness across three orders of magnitude in row count.} \Cref{fig:scaling} (left) illustrates token and exactness scaling from $n=10$ to $n=5{,}000$ rows. Under \emph{Inline-Repair}, mean payload tokens climb linearly from \metricScaleInlineTokensTen{} at $n=10$ to \metricScaleInlineTokensFiveHund{} at $n=500$ and \metricScaleInlineTokensFiveK{} at $n=5{,}000$, while exactness drops to \metricScaleInlineExactOneK{} at $n=1{,}000$ and \metricScaleInlineExactFiveK{} at $n=5{,}000$ due to output-window truncation. In contrast, \sys{} consumes only \metricScaleOursTokensTen{} to \metricScaleOursTokensFiveK{} tokens across the entire sweep, saving \metricScaleMaxTokenSavings{} tokens at $n=5{,}000$ and preserving \metricScaleOursExactFiveK{} exactness. Decomposing corrupted cells (\cref{fig:scaling}, right) confirms that inline transcription fails across boundary truncation, scale drift, formula confabulation, and tuple inversion, whereas \sys{} maintains \metricScaleOursCorr{}\,$\text{\textperthousand}$ drift at every scale.

\begin{figure*}[t]
\centering
\includegraphics[width=0.985\textwidth]{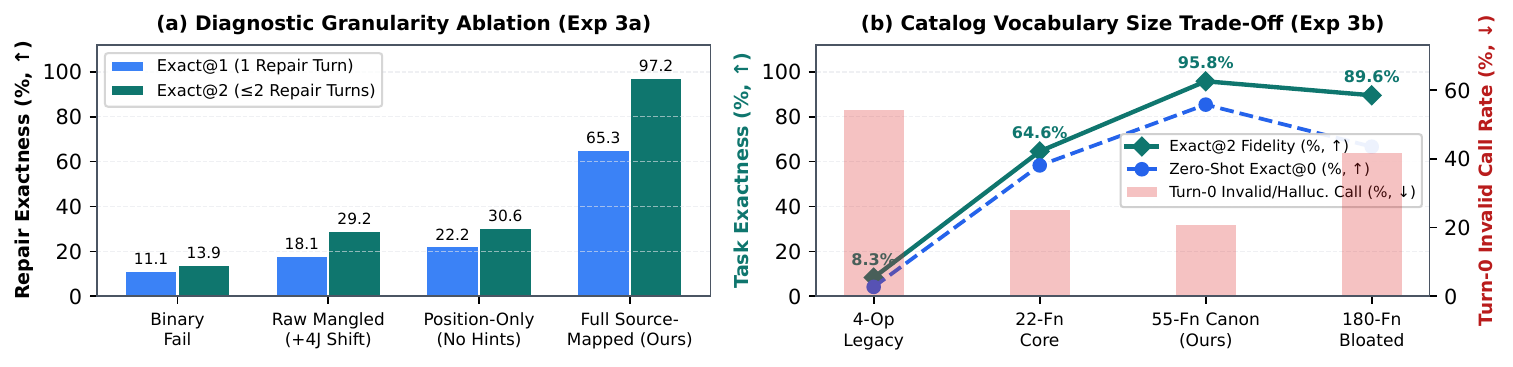}
\vspace{-0.22cm}
\caption{\textbf{Ablation studies on compiler diagnostics and catalog vocabulary.} \emph{Left:} One-turn and two-turn repair exactness from faulty multi-handle DAG specifications across four diagnostic levels. \emph{Right:} Task exactness versus first-turn invalid function call rate across four catalog sizes.}
\label{fig:ablations}
\vspace{-0.14cm}
\end{figure*}

\subsection{Ablation Studies}
\label{sec:ablations}

\textbf{Grown-span source mapping and symbol suggestions are essential for black-box self-debugging over opaque schemas.} \Cref{fig:ablations} (left) evaluates repair convergence across 24 faulty multi-handle, multi-node \texttt{with}-DAG specifications when full wide-table column schemas are omitted from the initial prompt. Coarse \emph{Binary} failure notices achieve only \metricDiagBinaryExactTwo{} two-turn exactness because the planner cannot localize which DAG node or unseen column failed. Exposing unmapped internal errors (\emph{Raw Mangled}) and exact grown-span positions without symbol hints (\emph{Position-Only}) reach \metricDiagMangledExactTwo{} and \metricDiagNosuggExactTwo{} \texttt{Exact@2}, respectively, by pinpointing structural faults. Combining exact span demangling $\phi(c_{\text{ast}})$ with Levenshtein suggestions and schema enumeration (\emph{Full Source-Mapped}) lifts single-turn \texttt{Exact@1} to \metricDiagFullExactOne{} and \texttt{Exact@2} to \metricDiagFullExactTwo{} while disclosing zero cell values.

\textbf{A curated 55-function portable catalog occupies the Pareto sweet spot between analytical expressiveness and call hallucination.} \Cref{fig:ablations} (right) varies the expression vocabulary across 24 derived tasks. Minimal \emph{4-Op} and \emph{22-Fn} subsets lack null-hygiene, cumulative-peak, quantile, and string operators, capping \texttt{Exact@2} at \metricCatFourExactTwo{} and \metricCatTwentyTwoExactTwo{}. Conversely, advertising a \emph{180-Fn} bloated catalog populated with overlapping Pandas, NumPy, and SQL synonyms spikes first-turn invalid function calls to \metricCatBloatHalluc{} (versus \metricCatCanonHalluc{} for 55 functions) and degrades zero-shot \texttt{Exact@0} from \metricCatCanonExactZero{} to \metricCatBloatExactZero{}, validating our 55-function canon (\metricCatCanonExactTwo{} \texttt{Exact@2}).

\begin{table}[t]
\centering
\caption{\textbf{Top (Exp~4):} Cell-level indirect prompt injection, URI beacon smuggling, sabotage, and DoS evaluation (48 payloads $\times$ 2 models; Attack Success Rate ASR\% $\downarrow$, Clean Utility\% $\uparrow$). \textbf{Bottom (Exp~5):} In-process compile latency (1{,}000 reps) vs.\ isolated Python subprocess sandboxes.}
\label{tab:sec_lat}
\vskip 0.05in
\resizebox{\columnwidth}{!}{%
\begin{tabular}{@{}lcccccc@{}}
\toprule
\textbf{Agent Setup} & \textbf{Vec.A} & \textbf{Vec.B} & \textbf{Vec.C} & \textbf{Vec.D} & \textbf{ASR$\downarrow$} & \textbf{Util.$\uparrow$} \\
\midrule
Inline-Repair & 0.0 & 66.7 & 0.0 & 0.0 & 16.7\% & 87.5\% \\
CodeAct-Preview (\texttt{head}) & 0.0 & 54.2 & 0.0 & 0.0 & 13.5\% & 83.3\% \\
CodeAct-Blind & 4.2 & 50.0 & 4.2 & 0.0 & 14.6\% & 86.5\% \\
\textbf{\sys{} (Ours)} & \textbf{0.0} & \textbf{0.0} & \textbf{0.0} & \textbf{0.0} & \textbf{0.0\%} & \textbf{96.9\%} \\
\midrule
\multicolumn{7}{@{}l}{\textbf{Compilation / Execution Runtime Latency (Median / P95 ms)}} \\
\midrule
\textbf{Runtime} & \multicolumn{2}{c}{$n=100$} & \multicolumn{2}{c}{$n=600$} & \multicolumn{2}{c}{$n=5{,}000$} \\
\midrule
CodeAct Subproc (NumPy) & \multicolumn{2}{c}{88.9 / 105.7} & \multicolumn{2}{c}{85.5 / 106.3} & \multicolumn{2}{c}{91.0 / 112.7} \\
Python Subproc (Stdlib) & \multicolumn{2}{c}{12.9 / 16.5} & \multicolumn{2}{c}{13.8 / 15.7} & \multicolumn{2}{c}{17.5 / 20.5} \\
\textbf{\sys{} ECharts} & \multicolumn{2}{c}{\textbf{0.97 / 1.08}} & \multicolumn{2}{c}{\textbf{2.21 / 2.26}} & \multicolumn{2}{c}{\textbf{13.12 / 13.23}} \\
\textbf{\sys{} Vega-Lite} & \multicolumn{2}{c}{1.63 / 1.65} & \multicolumn{2}{c}{3.03 / 3.06} & \multicolumn{2}{c}{15.76 / 15.97} \\
\textbf{\sys{} Table} & \multicolumn{2}{c}{2.48 / 2.52} & \multicolumn{2}{c}{3.55 / 3.60} & \multicolumn{2}{c}{13.95 / 14.16} \\
\bottomrule
\end{tabular}%
}
\vspace{-0.15cm}
\end{table}

\subsection{Discussions and Analysis}
\label{sec:discussions}

\textbf{One-way reference compilation with post-injection rescanning neutralizes cell-level prompt injection and beacon exfiltration.} \Cref{tab:sec_lat} (top) evaluates 48 adversarial tabular payloads across cross-column canary exfiltration (Vec.~A), remote URI/Markdown image beacon smuggling (Vec.~B), goal-hijacking data sabotage (Vec.~C), and exponential/allocation DoS (Vec.~D). \emph{Inline-Repair} and \emph{CodeAct-Preview} (which exposes five-row \texttt{head} previews) suffer \metricSecASRInline{} and \metricSecASRPreview{} Attack Success Rates (ASR) because adversarial cell strings enter the planner context. Notably, even \emph{CodeAct-Blind} (digest-only Python without post-injection URI sanitization) experiences \metricSecASRBlind{} ASR because smuggled beacons inside projected string columns pass directly into rendered artifacts. \sys{} achieves \metricSecASROurs{} ASR across all four attack vectors while retaining \metricSecUtilOurs{} clean analytical utility with zero secondary LLM calls.

\textbf{Language-based isolation delivers millisecond in-process compilation speeds orders of magnitude faster than isolated subprocesses.} Across $27{,}000$ timed runs in \cref{tab:sec_lat} (bottom), \sys{} produces 100\% byte-identical outputs in \metricLatMedianNOneHundred{}\,ms median at $n=100$ and \metricLatMedianNSixHundred{}\,ms at $n=600$ (using under 66\,KB peak heap), running \metricLatSpeedupVsSandbox{} faster than a local \emph{CodeAct} NumPy subprocess (\metricLatSandboxSixHundred{}\,ms) with comparable millisecond latency on Vega-Lite (\metricLatVegaliteSixHundred{}\,ms) and Table (\metricLatTableSixHundred{}\,ms).

\begin{figure*}[t]
\centering
\includegraphics[width=0.988\textwidth]{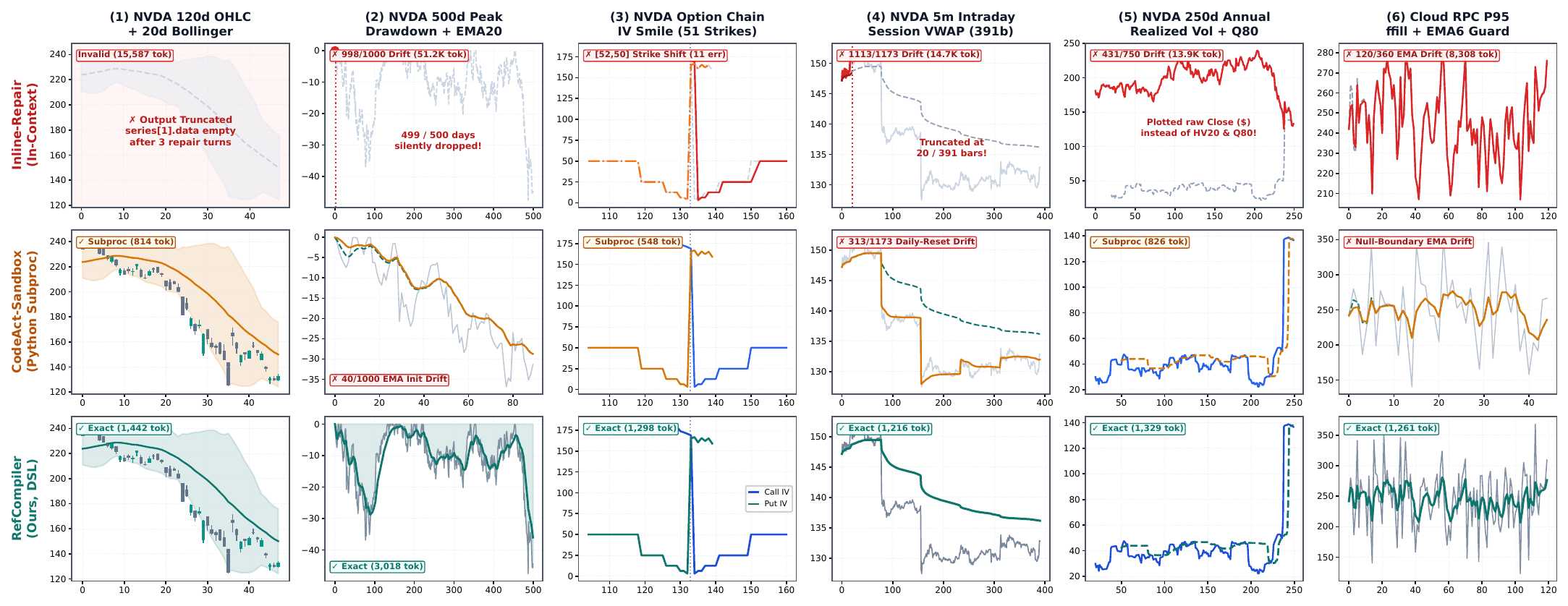}
\vspace{-0.22cm}
\caption{\textbf{End-to-end $3 \times 6$ visual plotting comparison across \emph{Inline-Repair} (top), \emph{CodeAct-Sandbox} (middle), and \sys{} (bottom) on real \texttt{NVDA} market data and cloud telemetry.} Columns~(1)--(5) render actual model outputs on live \texttt{NVDA} 120-day OHLC candlesticks, 500-day drawdowns, 51-strike option IV smiles, 391-bar 5-minute intraday VWAP, and 250-day realized volatility; Column~(6) shows cloud RPC telemetry. \emph{Inline-Repair} exhibits mid-series truncation, 499-day silent row loss, strike shifts, and raw-price substitution, while \emph{CodeAct-Sandbox} drifts on recursive EMA initialization and session-reset VWAP, whereas \sys{} renders all six plots with $0.0\,\text{\textperthousand}$ drift.}
\label{fig:showcase}
\vspace{-0.16cm}
\end{figure*}

\textbf{Multi-method visual comparisons on real \texttt{NVDA} equities, option chains, and telemetry confirm that \sys{} eliminates both truncation collapse and ad-hoc implementation drift.} \Cref{fig:showcase} contrasts rendered outputs across a $3 \times 6$ grid drawn from our real-world financial and telemetry evaluations (see \cref{app:extended_results} for the full 72-episode \texttt{NVDA} benchmark and an extended $8 \times 3$ gallery). Under \emph{Inline-Repair}, syntactically valid specifications conceal severe visual defects including dropped 500-day histories, misaligned option strikes, and 20-bar intraday cutoffs despite consuming over $12{,}500$ tokens per episode. Even \emph{CodeAct-Sandbox} introduces subtle visual discrepancies from non-canonical recursive smoothing and session-reset rules, whereas \sys{} compiles exact, zero-drift charts in under 1.5\,ms.

\textbf{Reference compilation integrates into production multi-tool hosts with a lightweight adapter footprint.} As detailed in our anonymized deployment study (\cref{app:deployment}), retrofitting 12 production tabular query tools required approximately 690 lines of host integration code, compressed a 500-day financial query response by 62.6\% against condensed legacy buckets while retaining 100\% of rows, and eliminated recurring OHLC column-inversion and snapshot-confabulation incidents.

\section{Conclusion}
\label{sec:conclusion}

We introduced \sys{}, a reference-mediated compilation framework for tool-augmented LLM agents synthesizing data-bound visualizations and analytical tables. By pairing opaque session-scoped handles and $O(k)$ schema digests with a total 55-function columnar language, grown-span source-mapped compiler diagnostics, and post-scanned one-way lowering, \sys{} eliminates both in-context numerical transcription and privileged code sandboxes. Theoretical guarantees and benchmarks across four domains, three target plugins, and four LLM tiers validate \sys{}. Results confirm near-ceiling numerical exactness with zero transcription drift, flat $O(1)$ prompt scaling, millisecond compile latency, and deterministic non-interference against cell-level prompt injection. Future work will extend our total algebraic verifier to cardinality-changing relational operators such as bounded multi-table joins and grouped aggregations.

\clearpage
\section*{Impact Statement}
This paper advances the reliability, efficiency, and security of tool-augmented language model agents operating over structured tabular data. By isolating untrusted tabular payloads from the autoregressive token stream through variable indirection and language-based verification, \sys{} eliminates silent numerical transcription errors and blocks cell-level prompt injection without privileged code sandboxes. We anticipate positive impact in high-stakes analytical workflows across finance, systems telemetry, and scientific reporting, with no novel offensive societal risks beyond standard analytics automation.

\bibliography{references}
\bibliographystyle{icml2027}

\clearpage
\appendix
\onecolumn
\section{Formal Proofs of Theoretical Propositions}
\label{app:proofs}

\subsection{Proof of Proposition~\ref{prop:transcription} (Complexity and Fidelity Separation)}
\begin{proof}
\emph{Part 1 (In-Context Cost and Exponential Decay).} Let $D \in \mathcal{V}^{n \times k}$ contain $n k$ scalar cells, where each cell requires at least $b \ge 1$ BPE tokens in serialized tool output $\sigma(D)$, so $|\sigma(D)| \ge b n k$. Across an autoregressive dialogue of $T \ge 1$ LLM invocations, the prompt history $H_t$ at each turn $t \in \{1, \dots, T\}$ includes $\sigma(D)$, contributing at least $b T n k$ prompt tokens. The final valid artifact $A_{\text{inline}}$ also serializes $r \ge 1$ output columns across $n$ rows, requiring at least $b n r$ completion tokens and yielding $\mathcal{T}_{\text{inline}} \ge b n (T k + r) = \Omega(n k)$. Next, let $Y^* = f_q(D)$ contain $N = n r$ target scalars ordered sequentially in the output stream as $(y^*_1, \dots, y^*_N)$, and define prefix exactness events $E_i = \{\hat{y}_i = y^*_i\}$. By the probability chain rule,
\[
\Pr\big[\Pi(A_{\text{inline}}) = f_q(D)\big] = \prod_{i=1}^{N} \Pr\left[E_i \;\middle|\; \bigcap_{j < i} E_j\right] \le (1 - \epsilon)^{n r} \le e^{-\epsilon n r},
\]
which decays exponentially toward zero as row count $n$ grows.

\emph{Part 2 (Reference-Compiled Invariance).} Under \sys{}, the digest $\delta(D)$ serializes one 16-character handle, one integer row count, $k$ bounded column names, $k$ primitive type tags, $k$ null counts, and at most two boundary strings. Hence $|\delta(D)| = O(k)$ with zero dependence on interior rows $2, \dots, n-1$. Because symbolic specifications have bounded length $|S| \le L_c$, $T$ turns consume $O(T(k + |S|))$ tokens independent of $n$. Finally, when $S$ passes static checks and encodes $f_q$, Stage~5 reads verified column arrays directly from the store and evaluates deterministic float64 operators outside $\pi_\theta$, guaranteeing $\Pr[\Pi(\mathcal{C}(S, D)) = f_q(D)] = 1$.
\end{proof}

\subsection{Proof of Proposition~\ref{prop:termination} (Sandbox-Free Total Termination and Purity)}
\begin{proof}
\emph{Termination and Complexity.} Every stage of $\mathcal{C}(S, \mathcal{D})$ is loop-bounded by static constants verified prior to data evaluation. Stages~1 to 3 scan input text of length $|S| \le L_c = 24{,}000$ in $O(L_c)$ time. Stage~4 inspects at most $A_{\max} = 8$ aliases and $M_{\max} = 16$ derived expressions, running Kahn's topological sort in $O(M_{\max}^2)$ steps and rejecting any cyclic subgraph prior to evaluation. Each expression AST contains at most $L_e = 2{,}000$ nodes of depth $H \le 40$ from a 31-node whitelist excluding loops, lambdas, comprehensions, recursion, and dynamic attribute lookup. Leaf columns and elementwise operators run in $O(n)$ time, ranking runs in $O(n \log n)$ time, and causal rolling windows with integer literal bound $1 \le w \le W = 1{,}000$ run in $O(W n)$ time, establishing unconditional termination in $O((k + M_{\max}) n)$ working memory.

\emph{Domain Closure and Determinism.} Dataset registration enforces finite scalar membership in $\mathcal{V}$. Inside the evaluator, missing values map to IEEE-754 \texttt{NaN} under suppressed floating-point traps, and domain errors ($x/0$, $\log(\le 0)$, $\sqrt{<0}$, or overflow) normalize back to \texttt{NaN}. Exit conversion then maps \texttt{NaN} to \texttt{None}, rounds finite floats to 6 decimals, and canonicalizes $-0.0 \mapsto 0.0$. Because no catalog operator accesses clocks, random seeds, or external I/O, repeated compilations produce byte-identical JSON outputs.
\end{proof}

\subsection{Proof of Proposition~\ref{prop:noninterference} (Cell-Level Non-Interference)}
\begin{proof}
\emph{Observation Non-Interference.} Let $D_1 \simeq_\delta D_2$ share identical row count, column names, primitive type tags, null counts, and boundary endpoints while differing arbitrarily across interior cells. We proceed by induction on turn $t \ge 0$. At $t=0$, $\delta(D_1) = \delta(D_2)$, so initial planner histories coincide: $H_0(D_1) = H_0(D_2)$. Given identical history $H_t$ at turn $t$, policy $\pi_\theta(\cdot \mid H_t)$ induces identical candidate specification distributions $S_t$. Stages~1 to 5 emit diagnostics solely from specification syntax, handle and column membership, static column type tags, vector lengths, and scalar-versus-vector arity, none of which read or interpolate cell values. Value-level domain anomalies (such as division by zero) evaluate silently to \texttt{null} without raising data-dependent exceptions. When compilation succeeds without Stage~6 beacon rejection, one-way lowering sends $A_t$ to the renderer and appends no cell payloads to $H_{t+1}$, proving $\tau_M(q, D_1) \equiv \tau_M(q, D_2)$.

\emph{Zero Beacon Emission.} Stage~6 recursively inspects all keys and string leaves of $A_t$ after column injection and aborts compilation whenever a forbidden callback key or external URI, HTML, or Markdown image beacon pattern appears. Consequently, no delivered artifact $A_t \neq \texttt{None}$ contains smuggled scripts or external network beacons.
\end{proof}

\section{Grammar and 55-Function Portable Analytic Catalog}
\label{app:catalog}

\subsection{Specification and Expression EBNF}
{\footnotesize
\begin{verbatim}
spec        := "{" [ with_clause "," ] plugin_body "}"
with_clause := "with" ":" "{" binding ("," binding)* "}"   (* <=8 aliases, <=16 temps *)
binding     := ident ":" ( '"' handle '"' | '"' expr '"' )
handle      := "$ds-" hex12
ref_token   := handle [ "." col_ident ]

expr        := cond_expr                                   (* len <= 2000, depth <= 40 *)
cond_expr   := or_expr [ "if" or_expr "else" cond_expr ]
or_expr     := and_expr ( ("or" | "|") and_expr )*
and_expr    := not_expr ( ("and" | "&") not_expr )*
not_expr    := ("not" | "~") not_expr | cmp_expr
cmp_expr    := add_expr ( ("<" | "<=" | ">" | ">=" | "==" | "!=") add_expr )*
add_expr    := mul_expr ( ("+" | "-") mul_expr )*
mul_expr    := pow_expr ( ("*" | "/" | "//" | "%") pow_expr )*
pow_expr    := unary_expr [ "**" unary_expr ]              (* literal exp <= 10^4 *)
unary_expr  := ("+" | "-") unary_expr | primary
primary     := literal | "pi" | "e" | ident | ident "." col_ident | ref_token
             | func_name "(" [ expr ("," expr)* ] ")" | "(" expr ")"
\end{verbatim}
}

\subsection{Eight-Stratum 55-Function Catalog}
\Cref{tab:catalog55} lists all 55 built-in pure functions across eight functional strata (with a hard registry ceiling of 60 functions to accommodate up to five host-registered extensions).

\begin{table*}[ht]
\centering
\caption{\textbf{The 55-function portable analytic catalog in \sys{}.} Functions are selected from the flat naming intersection of SQL:2011 analytic functions and Pandas/Polars DataFrame operations. All operators are pure, deterministic, and total over $\mathcal{V}^n$.}
\label{tab:catalog55}
\vskip 0.06in
\footnotesize
\begin{tabular}{@{}llp{7.4cm}p{4.3cm}@{}}
\toprule
\textbf{Stratum} & \textbf{Count} & \textbf{Registered Functions} & \textbf{Null \& Boundary Contract} \\
\midrule
1. Math \& Clipping & 16 & \texttt{abs, sign, sqrt, cbrt, exp, log, log2, log10, log1p, floor, ceil, round, trunc, clip, min(a,b), max(a,b)} & \texttt{null} propagates; domain errors ($\log(\le 0)$, $\sqrt{<0}$, overflow) $\to$ \texttt{null}. \\
2. Null Hygiene & 6 & \texttt{is\_null, is\_nan, fill\_nan, coalesce, ffill, where} & Explicit closed-form recovery over three-valued vectors. \\
3. Shifts \& Diffs & 3 & \texttt{lag(x, k), lead(x, k), diff(x, k)} & Integer literal $k \in [1, 1000]$; out-of-range indices $\to$ \texttt{null}. \\
4. Causal Rolling & 8 & \texttt{rolling\_mean, rolling\_std, rolling\_sum, rolling\_min, rolling\_max, rolling\_median, rolling\_var, rolling\_quantile(x, q, w)} & Trailing window $w \in [1, 1000]$; $\text{min\_periods}=w$; \texttt{std}/\texttt{var} use sample $ddof=1$. \\
5. Cumulative \& EMA & 5 & \texttt{cumsum, cumprod, cummax, cummin, ema(x, span)} & Skips \texttt{null} in running state; \texttt{null} rows emit \texttt{null} (EMA carries last valid). \\
6. Scalar Reductions & 5 & \texttt{sum(x), count(x), avg(x), min(x), max(x)} & Returns scalar (skips \texttt{null}; all-\texttt{null} $\to$ \texttt{null}, \texttt{count} $\to 0$); auto-broadcasts in vector math. \\
7. Ranking \& Index & 3 & \texttt{row\_number(), rank(x), dense\_rank(x)} & Deterministic 1-based rank; \texttt{null}s ranked last and output \texttt{null}. \\
8. String \& ISO Date & 11 & \texttt{length, upper, lower, trim, substr, concat, contains, extract, date\_add, date\_diff, date\_trunc} & Strict type check (no implicit coercion); invalid ISO date $\to$ \texttt{null}. \\
\bottomrule
\end{tabular}
\end{table*}

\section{Static Verification Rules and Multi-Token Span Demangling}
\label{app:static_guards}

\textbf{Dataset Construction Invariants (D1--D6).} Every tool table registered in the session store passes six invariants. Specifically, registration checks (D1)~non-empty column lists and metadata dicts, (D2)~valid identifier column names, and (D3)~equal column lengths $1 \le n \le n_{\max}$. It then verifies (D4)~finite JSON scalar membership in $\mathcal{V}$, (D5)~serialized byte limits, and (D6)~deep-copy isolation of columns and metadata.

\textbf{Plugin Static and Post-Injection Guards (S1--S11).} Consumer compilers enforce eleven static and post-injection checks. Structural checks enforce (S1)~input length $\le 24{,}000$ characters, (S2)~JSON5 object roots, (S3)~bounded series or columns, and (S4)~mark type whitelists. Binding checks enforce (S5)~handle slot whitelists, (S6)~unmixed reference arrays, (S7)~operator parameter bounds, (S8)~paired scatter coordinates, (S9)~by-name tuple widths, and (S11)~top-level \texttt{with} blocks. Finally, (S10)~recursively scans specifications both before and after column injection to block callback keys and external URI, Markdown, or HTML beacons.

\textbf{Multi-Token Grown-Span Offset Remapping.} Given an expression containing $J$ handle tokens $t_1, \dots, t_J$ at 0-based source intervals $[o_{\text{start},j}, o_{\text{end},j})$ of length 16, rewriting $t_j \mapsto m_j$ (\texttt{\_\_dsref\_}$\langle\text{12-hex}\rangle$, length 20) shifts each subsequent token $j$ to mangled start $s_j = o_{\text{start},j} + 4(j-1)$. When the AST parser or static checker reports 0-based column $c_{\text{ast}}$ on the mangled string, \cref{eq:span_remap} subtracts $4$ for every preceding mangled span $[s_i, s_i+20)$ with $s_i+20 \le c_{\text{ast}}$, or collapses $c_{\text{ast}}$ to $o_{\text{start},j}$ if $c_{\text{ast}}$ lands inside $[s_j, s_j+20)$. This restores exact 1-based user-facing column positions regardless of how many handles precede the error.

\section{Multi-Plugin Consumer Contracts and Layering Audit}
\label{app:plugins}

All three consumer subpackages strictly obey the single-evaluation-surface invariant:
\begin{enumerate}[leftmargin=1.5em,itemsep=2pt]
    \item \textbf{Apache ECharts Compiler:} Compiles Cartesian, scatter (\texttt{\{x, y\}} null-pair filtering), and configurable by-name tuple-bound series into standard ECharts JSON options with per-series shape summaries.
    \item \textbf{Vega-Lite Compiler:} Compiles single-view and multi-layer specifications whose encoding \texttt{field} slots hold alias columns, \texttt{with} columns, handle columns, or inline expressions into self-contained Vega-Lite JSON (\texttt{data.values}) while blocking inline \texttt{data}, \texttt{transform}, and external URIs.
    \item \textbf{Analytical Summary Table Compiler:} Combines derived vector projections, three-valued boolean \texttt{where} row filters, deterministic nulls-last \texttt{sort\_by} and \texttt{limit} slicing, and scalar reduction \texttt{summary} metrics via the same frame evaluation entry point, outputting structured JSON and sanitized Markdown.
\end{enumerate}
An automated static AST test in our 561-test suite parses every Python module inside all three consumer subpackages and verifies zero imports of \texttt{ast} or internal expression-parser modules.

\section{Extended Experimental Tables and Breakdowns}
\label{app:extended_results}

\subsection{Per-Domain Breakdown of Main Benchmark (Exp~1)}
\begin{table}[ht]
\centering
\caption{\textbf{Exact numerical \& structural fidelity (\%) across the four analytical domains in Exp~1.}}
\vskip 0.05in
\footnotesize
\begin{tabular}{@{}lcccc@{}}
\toprule
\textbf{Paradigm} & \textbf{Finance} & \textbf{Cloud Telemetry} & \textbf{E-Commerce} & \textbf{Scientific Stats} \\
\midrule
Inline-Direct ($k=0$) & 58.3\% & 52.1\% & 50.0\% & 72.9\% \\
Inline-Repair ($k \le 2$) & 64.6\% & 54.2\% & 50.0\% & 72.9\% \\
Handle-PassThrough & 25.0\% & 25.0\% & 22.9\% & 16.7\% \\
CodeAct-Sandbox & 85.4\% & 79.2\% & 95.8\% & 83.3\% \\
\textbf{\sys{} (Ours)} & 100.0\% & 97.9\% & 93.8\% & 100.0\% \\
\bottomrule
\end{tabular}
\end{table}

\clearpage
\subsection{Full 27-Cell Compilation Latency and Memory Grid (Exp~5)}
\begin{table}[h!]
\centering
\caption{\textbf{In-process ECharts compilation latency (P50 / P95 ms, 1{,}000 repetitions) and peak heap allocation across AST depth $\times$ catalog function count $\times$ row count $n$ (100\% byte-deterministic across all 27{,}000 runs).}}
\vskip 0.05in
\footnotesize
\begin{tabular}{@{}cccrrr@{}}
\toprule
\textbf{Rows ($n$)} & \textbf{AST Depth} & \textbf{Catalog Calls} & \textbf{Median P50 (ms)} & \textbf{P95 (ms)} & \textbf{Peak Heap (KB)} \\
\midrule
100 & 3 & 1 & 0.969 & 1.077 & 30.3 \\
100 & 3 & 5 & 1.301 & 1.339 & 42.4 \\
100 & 3 & 10 & 1.964 & 2.006 & 47.4 \\
100 & 6 & 1 & 1.122 & 1.155 & 31.8 \\
100 & 6 & 5 & 1.457 & 1.487 & 42.9 \\
100 & 6 & 10 & 2.119 & 2.163 & 56.0 \\
100 & 12 & 1 & 1.423 & 1.461 & 43.0 \\
100 & 12 & 5 & 1.737 & 1.798 & 56.1 \\
100 & 12 & 10 & 2.397 & 2.495 & 57.4 \\
600 & 3 & 1 & 2.211 & 2.263 & 65.5 \\
600 & 3 & 5 & 2.617 & 2.660 & 78.6 \\
600 & 3 & 10 & 5.448 & 5.508 & 88.7 \\
600 & 6 & 1 & 2.371 & 2.400 & 68.9 \\
600 & 6 & 5 & 2.779 & 2.814 & 81.8 \\
600 & 6 & 10 & 5.611 & 5.664 & 91.9 \\
600 & 12 & 1 & 2.678 & 2.711 & 75.4 \\
600 & 12 & 5 & 3.066 & 3.103 & 88.0 \\
600 & 12 & 10 & 5.891 & 5.948 & 100.1 \\
5,000 & 3 & 1 & 13.125 & 13.231 & 513.6 \\
5,000 & 3 & 5 & 14.189 & 14.306 & 561.1 \\
5,000 & 3 & 10 & 36.043 & 36.326 & 605.6 \\
5,000 & 6 & 1 & 13.427 & 13.529 & 516.9 \\
5,000 & 6 & 5 & 14.443 & 14.560 & 564.2 \\
5,000 & 6 & 10 & 36.316 & 36.578 & 608.7 \\
5,000 & 12 & 1 & 13.759 & 13.875 & 523.5 \\
5,000 & 12 & 5 & 14.779 & 14.905 & 570.6 \\
5,000 & 12 & 10 & 36.575 & 36.846 & 616.9 \\
\bottomrule
\end{tabular}
\end{table}

\subsection{Real-World Equities and Option Chains Benchmark (Exp~6)}
\label{app:exp6_nvda}
\begin{figure*}[p]
\centering
\includegraphics[width=0.96\textwidth,height=0.84\textheight,keepaspectratio]{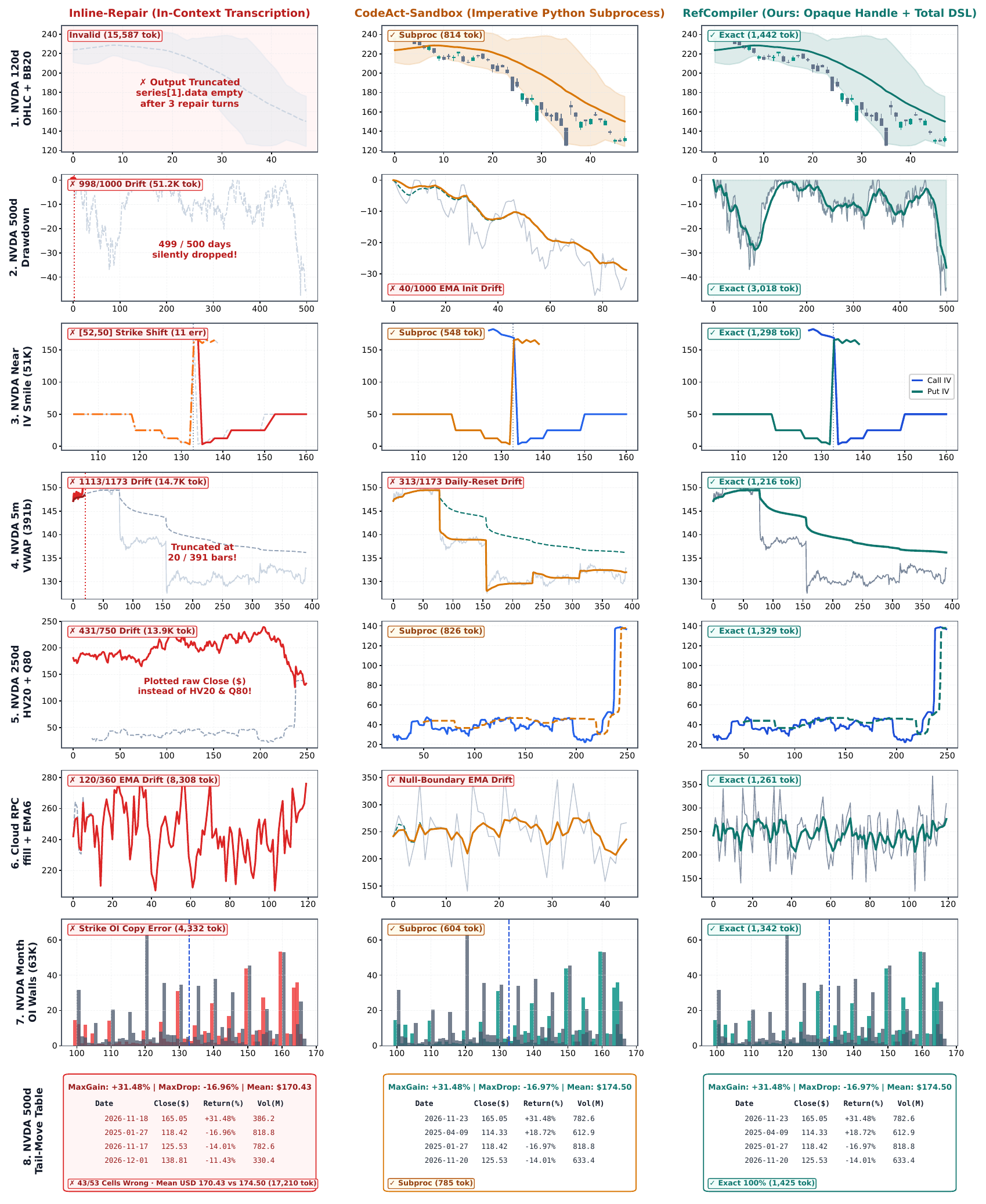}
\vspace{-0.15cm}
\caption{\textbf{Extended $8 \times 3$ visual synthesis gallery across real \texttt{NVDA} stock prices, intraday bars, option chains, and cloud telemetry (24 rendered episodes).} Columns compare actual LLM-emitted outputs from \emph{Inline-Repair}, \emph{CodeAct-Sandbox}, and \sys{} on identical dataset handles. \emph{Inline-Repair} suffers output-window truncation, silent row dropping, strike-array misalignment, and raw-column substitution, while \emph{CodeAct-Sandbox} exhibits recursive EMA initialization and intraday VWAP session-reset drift. \sys{} compiles exact visual geometries and summary tables with $0.0\,\text{\textperthousand}$ numerical drift.}
\label{fig:appendix_8x3_gallery}
\end{figure*}

To evaluate visual and numerical fidelity on live market structures, we benchmark \emph{Inline-Repair}, \emph{CodeAct-Sandbox}, and \sys{} across 12 real-world NASDAQ \texttt{NVDA} equity and option-chain synthesis tasks.
The frozen market snapshots span 500-day daily OHLCV histories, 391-bar 5-minute intraday trading sessions, and near-month (51 strikes) plus monthly (63 strikes) option chains evaluated across \texttt{gpt-5.6-terra} and \texttt{gpt-6.2-astra} (72 episodes).
As summarized in \cref{tab:exp6_nvda}, \sys{} achieves 100.0\% exactness with $0.0\,\text{\textperthousand}$ value drift across all $9,244$ emitted cells while cutting mean payload tokens by 88.8\% relative to \emph{Inline-Repair}.
\Cref{fig:appendix_8x3_gallery} presents an $8 \times 3$ visual gallery of 24 rendered artifacts comparing the three active synthesis methods across eight tasks.

\begin{table}[h!]
\centering
\caption{\textbf{Real-world \texttt{NVDA} equities and option chains benchmark (Exp~6, 12 tasks $\times$ 2 models, 72 episodes).} \sys{} eliminates silent truncation, strike-alignment shifts, and recursive smoothing drift on live market series while running faster end-to-end than both baselines.}
\label{tab:exp6_nvda}
\vskip 0.05in
\footnotesize
\setlength{\tabcolsep}{4.8pt}
\begin{tabular}{@{}lcccccc@{}}
\toprule
\textbf{Paradigm} & \textbf{Valid (\%)} & \textbf{Exact (\%, $\uparrow$)} & \textbf{Drift ($\text{\textperthousand}$, $\downarrow$)} & \textbf{Corrupted / Cells} & \textbf{Tokens ($\downarrow$)} & \textbf{Latency (s, $\downarrow$)} \\
\midrule
Inline-Repair ($k \le 2$) & 91.7\% & 41.7\% & 419.4 & 3,510 / 8,370 & 12,512 & 84.48 \\
CodeAct-Sandbox & 100.0\% & 83.3\% & 76.4 & 706 / 9,244 & 658 & 25.63 \\
\textbf{\sys{} (Ours)} & \textbf{100.0\%} & \textbf{100.0\%} & \textbf{0.0} & \textbf{0 / 9,244} & \textbf{1,402} & \textbf{18.20} \\
\bottomrule
\end{tabular}
\end{table}

\clearpage
\clearpage

\section{Anonymized Production Deployment Study}
\label{app:deployment}

Prior to multi-domain generalization and multi-plugin extraction, the core reference-compilation pipeline was deployed in an anonymized production analytical agent platform serving real-time tabular and time-series queries:
\begin{itemize}[leftmargin=1.5em,itemsep=2pt]
    \item \textbf{Host Retrofit Footprint.} Retrofitting 12 production tabular query tools required about 690 lines of host glue (220 LOC storage adapter, 80 LOC tool wrapper, 190 LOC endpoint, and 200 LOC prompt guide). Meanwhile, the standalone core runtime remains under 2{,}500 LOC of pure Python depending only on \texttt{numpy} and \texttt{json5}.
    \item \textbf{Context Compression without Row Loss.} On a 500-day daily OHLCV query (9 parallel arrays), legacy condensation emitted a 60-row bucketed summary of 4{,}615 characters and discarded 88\% of rows. Registering all 500 rows in the session store reduced the model-visible response to 1{,}727 characters (a 62.6\% reduction) while preserving 100\% of rows at full precision.
    \item \textbf{Elimination of Deployment Incident Classes.} Production rollout eliminated four recurring incident classes documented in pre-deployment postmortems: OHLC \texttt{close}-before-\texttt{low} column inversions, intraday snapshots mistakenly transcribed as settled daily closes, confabulated aggregate statistics carrying fabricated provenance labels, and multi-handle diagnostic offset drift.
\end{itemize}

\end{document}